\documentclass{article}
\usepackage{microtype,graphicx,booktabs}
\usepackage{hyperref}

\usepackage[preprint]{icml2027}
\hypersetup{pdfsubject={Preprint}}
\usepackage{amsmath,amssymb}
\usepackage{tikz}
\usetikzlibrary{arrows.meta,positioning,calc}
\definecolor{route}{HTML}{006B70}
\definecolor{oper}{HTML}{A54821}
\definecolor{ink}{HTML}{193551}
\definecolor{grid}{HTML}{CEDAE0}
\definecolor{muted}{HTML}{536876}

\icmltitlerunning{From Digits to Operands}
\begin{document}
\twocolumn[
\icmltitle{From Digits to Operands:\texorpdfstring{\\}{ }The Granularity of Information Routing in Transformer Arithmetic}
\begin{icmlauthorlist}
\icmlauthor{Jiamu Kang}{thu}
\icmlauthor{Jieying Tang}{thu}
\icmlauthor{Yangdong Deng}{thu}
\end{icmlauthorlist}
\icmlaffiliation{thu}{Tsinghua University}
\icmlcorrespondingauthor{Yangdong Deng}{dengyd@tsinghua.edu.cn}
\icmlkeywords{mechanistic interpretability, arithmetic, activation patching, autoregressive generation}
\vskip 0.3in
]
\printAffiliationsAndNotice{}
\begin{abstract}
When an attention head reads a number, which digits influence the answer? We test digit and operand transfer on 1,024 arithmetic problems shared by three transformers. After an early query change in Ouro-2.6B, one head appears to favor tens even when injected vectors have equal length. Moving the intervention by one token changes this conclusion. We select 512 new problems where changing the units digit of the first operand to either donor's leaves the answer's first digit unchanged. With that digit fixed, injecting the same units vector at the prompt end yields one hit in 1,024 trials, versus 440 when predicting the second digit. With the head's own attention weights, reading a complete donor at both steps yields 540 whole-operand matches in free generation, versus zero at either step alone. Digit-by-digit answer editing could also produce these matches. On multiplication, only 36 of 1,584 trials (2.27\%) with distinct predictions match recomputation, versus one for a fixed offset. The numerical effect of a read depends on when the model can use it.
\end{abstract}

\section{Introduction}
Ouro answers $66+11$ with 77. After an early query change that preserves 77, we let one head read the values at both digits of 75 in place of those at 66. The model answers 87, as if it had read 76. We move the same substitution one token later. Now the answer is 76, as if it had read 65. When the head reads the donor at both steps, the model answers 86, the sum of 75 and 11 (Figure~\ref{fig:example}).

\begin{figure}[t]
\centering
\begin{tikzpicture}[x=1cm,y=1cm,font=\small]
\fill[ink!6,rounded corners] (0,3.11) rectangle (7.93,4.25);
\node[ink,anchor=west] at (.12,3.89) {\textbf{Requested}\quad $66 + 11 = 77$};
\node[muted,anchor=west] at (.12,3.44) {Other row\quad $44 + 22 = 66$};
\node[ink] at (5.94,3.69) {Ouro L14 H1};
\node[ink,anchor=west] at (0,2.72) {When the head reads};
\node[ink] at (5.07,2.72) {Donor 75};
\node[ink] at (6.96,2.72) {Donor 50};
\draw[grid] (0,2.41)--(7.93,2.41);
\foreach \yy/\lab/\aa/\bb in {2/Before digit 1/8/6,1.28/Before digit 2/6/1,.56/Before both/86/61}{
\node[anchor=west] at (0,\yy) {\lab};}
\foreach \xx/\ttt/\uuu in {5.07/8/6,6.96/6/1}{
\node[font=\large] at (\xx,2) {$\mathbf{\color{route}\ttt}7$};
\node[font=\large] at (\xx,1.28) {$7\mathbf{\color{oper}\uuu}$};
\node[font=\large] at (\xx,.56) {$\mathbf{\color{route}\ttt}\mathbf{\color{oper}\uuu}$};}
\draw[route,thick] (0,.14)--(7.93,.14);
\end{tikzpicture}
\caption{Observed greedy answers on one timing board. The early query comes from a request for the other row. This change alone leaves 77 intact. We substitute both donor values in passes three and four, using the attention weights at each step. Colors mark changed output digits.}
\label{fig:example}
\end{figure}

The example poses a problem for interpreting attention interventions. A head can appear to transmit a single digit when tested at one position, yet support a whole-number answer when tested twice. Even that answer leaves open whether the model used the new number in arithmetic or wrote the answer one digit at a time.

An earlier experiment on Inkling 2 Mini \citep{tml} motivated our use of competing answers. Restoring eight queries after a row edit left only 6 of 256 responses correct. Yet just 129 of the 250 errors returned the previous row's answer. Intervening on smaller head sets often mixed numbers from different rows. Only 42 of 1,024 groups passed all eight tests of independently changing two sources and an operation (Appendix~\ref{app:old}). Accuracy alone obscures which information changed.

We predict the exact integers implied by different substitutions, then classify unconstrained outputs. First we vary the receiving positions and passes in three models. We then hold the site fixed in Ouro and vary the donor, the size of its contribution and the step of generation. Moving the same units vector from the prompt end to the next step increases target hits by 42.87 percentage points with the first answer digit fixed. Finally, we use multiplication to test a specific rival explanation, a fixed additive shift in the answer.

\section{A common test of numerical transfer}
\label{sec:design}
\subsection{Inputs and distinguishable outcomes}

We construct a new set of 1,024 number groups shared across Inkling, Ouro-2.6B \citep{ouro}, and Qwen3-4B-Instruct-2507 \citep{qwen}. A group contains a recipient board with two rows, six numerical donor boards, and all associated requests. The recipient requests $a+\sigma b$ from one row. The other row contains $(c,d)$. Alternative requests change the row, the operation, or both. We balance operation, label set, requested row, display order, template, and carry or borrow. All targets are positive two-digit integers.

Let $u,v$ be new numbers for the first and second roles. For each role, the original and new number differ in both digits. Define
\begin{align}
t(a,u)&=10\lfloor u/10\rfloor+(a\bmod 10),\\
e(a,u)&=10\lfloor a/10\rfloor+(u\bmod 10).
\end{align}
We construct three donors for the first role using $t(a,u)$, $e(a,u)$, and $u$, with the other fields held fixed across these donors. We construct the second-role donors independently. A causal prefix at the supplied position excludes the recipient's other operand. A second-role donor can see a different first number. We exclude recipient numbers from the donor fillers.

\begin{table}[t]
\caption{Ten distinct answers on one shared board. The donors supply 61 and 23. Here the first donor and the other row share a tens digit, an ambiguity tested in Section~\ref{sec:equal}. A row denotes a candidate answer, regardless of which intervention produced it.}
\label{tab:targets}
\centering\small
\begin{tabular}{@{}llrr@{}}
\toprule
Change & Symbol & Expression & Answer\\
\midrule
None & $N$ & $47+12$ & 59\\
First tens & $T_1$ & $67+12$ & 79\\
First units & $U_1$ & $41+12$ & 53\\
First number & $F$ & $61+12$ & 73\\
Second tens & $T_2$ & $47+22$ & 69\\
Second units & $U_2$ & $47+13$ & 60\\
Second number & $S$ & $47+23$ & 70\\
Both numbers & $FS$ & $61+23$ & 84\\
Other row & $R$ & $63+31$ & 94\\
Opposite sign & $O'$ & $47-12$ & 35\\
\bottomrule
\end{tabular}
\end{table}

We require the ten answers in Table~\ref{tab:targets} to be distinct under each sign, separately. We also exclude the new numerical targets from the original board's eight possible answers and from the board numbers. The natural mathematical answer of each donor differs from every target for the main request. We separately check the donor's actual greedy output. This design makes copying a limited set of familiar answers testable. It leaves open a larger implicit set of candidates.

\subsection{Which part of the read changes?}
\label{sec:patch}
For head $h$ at receiving position $p$ (the prompt end unless otherwise stated), write $w_{hpj}$ for its attention weight on position $j$, $V_{g(h),j}$ for the value of its key/value group, and $D_j$ for the donor at a selected position. A local intervention computes
\begin{equation}
\widetilde z_{hp}=z_{hp}+
\sum_{j\in P} w_{hpj}
\left(V^{D_j}_{g(h),j}-V_{g(h),j}\right).
\label{eq:value}
\end{equation}
We implement this by recomputing the weighted sum and replacing only the selected head outputs at $p$. Keys and queries at that read are unchanged. Subsequent layers and passes evolve from the intervened state. The donor does not supply an answer vector. For $FS$, the values come from two different donors.

\paragraph{Content and position.}
In a \emph{content} intervention, $P$ contains every token of the chosen field. We vary whether the donor number differs in one digit or both. In a \emph{position} intervention, the donor differs in both digits and $P$ contains only the tens or units token. The second token can already depend on the first. These tests therefore address different questions. Inkling represents a two-digit number with one token, so only content interventions are available there.

\paragraph{Receiving scope.}
A final-position intervention can target a single query head, a group, or all heads of a layer. In a separate condition for models with shared values, we retain the substitution in the value cache. Other positions and subsequent decoding can then use the new values. Another comparison repeats the same local substitution in more passes. These changes broaden the routes by which a value can act. They do not isolate a change in the value's representation.

\paragraph{Read sites.}
Inkling runs layers 6--17 four times between six initial and six final layers. We intervene at layer 17 in pass four. Ouro repeats 48 layers four times. We intervene at layer 14 in passes three and four. Qwen is feedforward and we intervene at layer 23. We use zero-based layers and heads and one-based passes. The timing experiment also intervenes at the first answer token in Ouro. The sites were motivated by earlier experiments. They differ in remaining depth, query count, and access to shared values (Appendix~\ref{app:sites}).

\subsection{Scoring and inference}
We score the first greedy integer followed by a non-digit boundary. Missing boundaries and parse failures count as failures. For a candidate $y$, we also sum the conditional log probabilities of all its tokens, excluding the boundary. Generation is unconstrained. We keep all groups, including those with a wrong natural prediction.

We report paired percentile intervals from 10,000 resamples of number groups. We keep all conditions for a group together. We use two-sided centered bootstrap tests for cross-model analyses and paired sign flips for the Ouro-specific tests, with Holm adjustment within each family. We distinguish a reliable difference from a large effect. The shared cross-model comparisons require a five-point effect and consistent template directions for a strong claim. Multiplication has a separate ten-point criterion. The intervals describe variation over these problems with fixed weights and intervention sites.

\section{What reaches the answer?}
\label{sec:scope}
\begin{table*}[t]
\caption{Exact integer hits on 1,024 shared groups, without an earlier perturbation. The first seven columns count answers corresponding to the named \emph{content} intervention. The last two count competing tens-only answers under whole-number interventions. Every read uses all query heads at the final prompt position. The last row is an exploratory timing change on the same groups.}
\label{tab:main}
\centering
\begin{tabular}{@{}llrrrrrrrrr@{}}
\toprule
& &\multicolumn{7}{c}{Intervention and target agree} &\multicolumn{2}{c}{Partial transfer}\\
\cmidrule(lr){3-9}\cmidrule(l){10-11}
Model & Site & $T_1$ & $U_1$ & $F$ & $T_2$ & $U_2$ & $S$ & $FS$ & $F\to T_1$ & $S\to T_2$\\
\midrule
Inkling & L17, pass 4 &146&116&91&979&1003&\textbf{994}&102&39&10\\
Ouro & L14, passes 3--4 &318&6&0&0&0&0&0&\textbf{326}&0\\
Qwen & L23 &946&149&200&965&173&184&154&\textbf{437}&\textbf{448}\\
\midrule
Inkling & L17, passes 3--4 &\multicolumn{2}{c}{---}&595&\multicolumn{2}{c}{---}&1022&656&45&0\\
\bottomrule
\end{tabular}
\end{table*}

With unmodified prompts, Inkling, Ouro and Qwen solve 1,018, 1,023 and 1,022 of the 1,024 recipient problems, respectively. All ten natural prompts, including the donors, are correct for all three models on 950 groups. The differences below arise despite similarly high natural accuracy.

\subsection{A whole-field intervention can have a partial effect}
Table~\ref{tab:main} distinguishes the information we change from the information that predicts the resulting answer. For example, the $T_1$ column asks whether supplying a donor that differs only in its tens digit produces the corresponding sum or difference. The $F\to T_1$ column asks whether that same answer appears when the donor differs in \emph{both} digits. Each trial in the latter column is also eligible for the $F$ column, but the two outcomes cannot coincide.

In Ouro, replacing the first field at all heads in L14 produces the tens-only answer 326 times and the full answer zero times. In Qwen, the tens-only answer is also more common than the whole-number answer for both roles. The differences in the opposite direction, whole minus tens-only, are $-23.14$ and $-25.78$ points. Both contradict the predicted preference for complete transfer (Holm $p<.001$). Across models, none of the all-head hits for $F$, $S$, or $FS$ coincides with the corresponding numerical donor's actual top answer.

Inkling provides a counterexample to a general preference for partial transfer. Replacing its second number produces the whole-number answer 994 times. Replacing its first produces the whole-number answer only 91 times and leaves the original answer intact 805 times. A joint substitution produces the joint target on 102 groups and the answer for the second substitution alone on 560. Both numbers occupy a single token each. Token count alone cannot explain this asymmetry.

\subsection{Content and physical location come apart}
In Qwen, a donor with a changed second-operand tens digit and the original units digit yields 965 hits when we substitute both tokens. From a donor with both digits changed, substituting just the tens token yields \emph{zero} hits for the same numerical target. The analogous first-operand counts are 946 and 529. One explanation is that the later token has contextualized the preceding digit. This comparison jointly changes donor context and the positions included in the read. It cannot identify the contents of the later token in isolation. It does establish that the two procedures give very different answers to the same question about tens transfer.

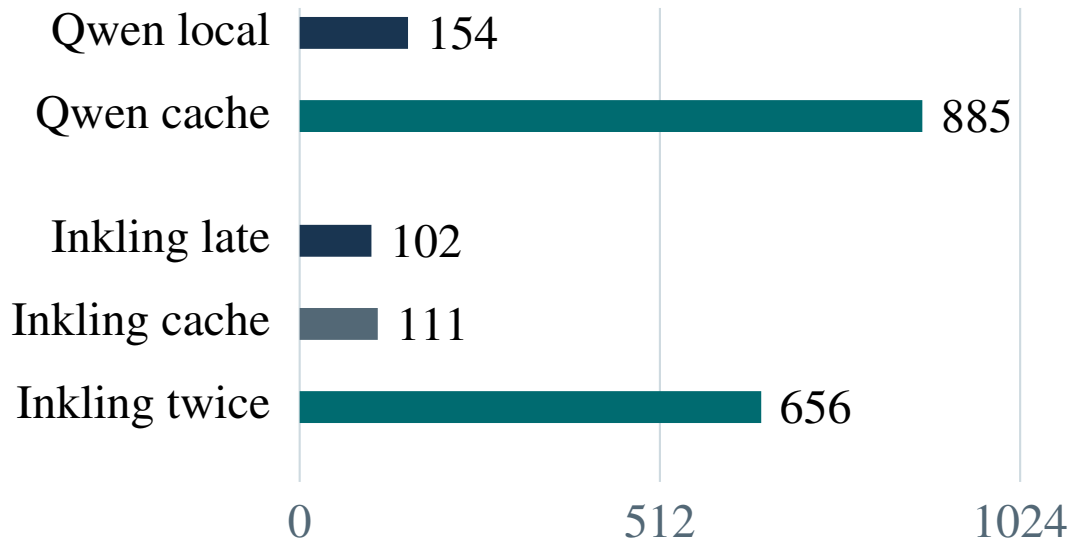
\begin{figure}[t]
\centering
\begin{tikzpicture}[x=.00465cm,y=.55cm,font=\footnotesize]
\foreach \x in {0,512,1024}{
\draw[grid] (\x,0.6)--(\x,6.3);
\node[muted,below] at (\x,.55) {\x};}
\foreach \y/\n/\lab/\col in {6/154/Qwen local/ink,5/885/Qwen cache/route,3.5/102/Inkling late/ink,2.5/111/Inkling cache/muted,1.5/656/Inkling twice/route}{
\node[anchor=east] at (-15,\y) {\lab};
\draw[\col,line width=6pt] (0,\y)--(\n,\y);
\node[anchor=west] at (\n,\y) {\n};}
\end{tikzpicture}
\caption{Two new operands, same target. Local reads affect only the final prompt position. Cache substitutions persist. Inkling's last condition repeats the local read one pass earlier as well. Counts are out of 1,024.}
\label{fig:scope}
\end{figure}

\subsection{Changing the scope changes the conclusion}
In Qwen, allowing all positions to use the modified values in the shared cache raises joint transfer from 154 to 885, a paired gain of 71.39 points [68.46, 74.22] (Figure~\ref{fig:scope}). The same change in Inkling's last pass raises the count from 102 to 111. In an exploratory extension, we instead repeat Inkling's local read in passes three and four. The joint count rises to 656, a gain of 54.10 points [51.07, 57.13] over pass four alone. First-operand transfer rises from 91 to 595. Thus even with the same recipient, donor and physical layer, the apparent granularity depends on when and where the intervention acts.

The contrast between models is smaller and less stable. Qwen exceeds Inkling on local joint transfer by 5.08 points [2.15, 8.01]. On the 950 groups with all natural answers correct, the gap is 4.84 points, below our five-point threshold. The larger within-model changes make a ranking by architecture difficult to justify.
\section{Which digit reaches the answer, and when?}
\label{sec:conditional}

\begin{figure*}[t]
\centering
\begin{tikzpicture}[x=1cm,y=1cm,font=\footnotesize]
\node[anchor=west,ink] at (0,3.50) {\textbf{A}\quad Whole first operand supplied to L14 H1};
\foreach \x/\c/\lab in {0/ink/Original,2/route/Tens only,4.2/oper/Full,5.5/grid/Other}{
\fill[\c] (\x,2.87) rectangle +(0.24,0.22);
\node[anchor=west] at (\x+.25,2.98) {\lab};}
\foreach \y/\a/\b/\c/\lab in {2.15/684/323/0/Unperturbed,1.35/230/673/1/Perturbed}{
\node[anchor=east] at (2.20,\y) {\lab};
\fill[grid] (2.3,\y-.27) rectangle (7.92,\y+.27);
\fill[ink] (2.3,\y-.27) rectangle (2.3+5.62*\a/1024,\y+.27);
\fill[route] (2.3+5.62*\a/1024,\y-.27) rectangle ({2.3+5.62*(\a+\b)/1024},\y+.27);
\fill[oper] ({2.3+5.62*(\a+\b)/1024},\y-.27) rectangle ({2.3+5.62*(\a+\b+\c)/1024},\y+.27);
\node[white] at (2.3+2.81*\a/1024,\y) {\a};
\node[white] at ({2.3+5.62*(\a+.5*\b)/1024},\y) {\b};}
\node[anchor=west,oper] at (.1,.49) {Full transfer occurs 0 and 1 times, respectively.};
\draw[grid] (8.35,.18)--(8.35,3.79);
\node[anchor=west,ink] at (8.65,3.50) {\textbf{B}\quad Interaction for the specified new answer};
\foreach \x in {0,10,20,30,40}{
\draw[grid] (11.7+.10*\x,.83)--(11.7+.10*\x,3.13);
\node[muted] at (11.7+.10*\x,.57) {\x};}
\foreach \y/\m/\l/\u/\lab in {2.93/35.16/32.13/38.19/Tens $\to T_1$,2.31/-.49/-.98/-.10/Units $\to U_1$,1.69/33.79/30.76/36.91/Both $\to T_1$,1.07/.10/0/.29/Both $\to F$}{
\node[anchor=east] at (11.34,\y) {\lab};
\draw[route,very thick] (11.7+.10*\l,\y)--(11.7+.10*\u,\y);
\fill[ink] (11.7+.10*\m,\y) circle (2.25pt);}
\node[muted] at (13.7,.12) {$J$ (percentage points)};
\end{tikzpicture}
\caption{Two ways of asking what transferred in Ouro. \textbf{A} Both input tokens are replaced in both conditions. Only the earlier query differs. Other includes all remaining answers. \textbf{B} Labels give the tokens read and the target scored. The same two-token intervention gives $J=33.79$ points for a tens edit and $0.10$ for a whole-operand edit. Intervals resample 1,024 groups.}
\label{fig:conditional}
\end{figure*}
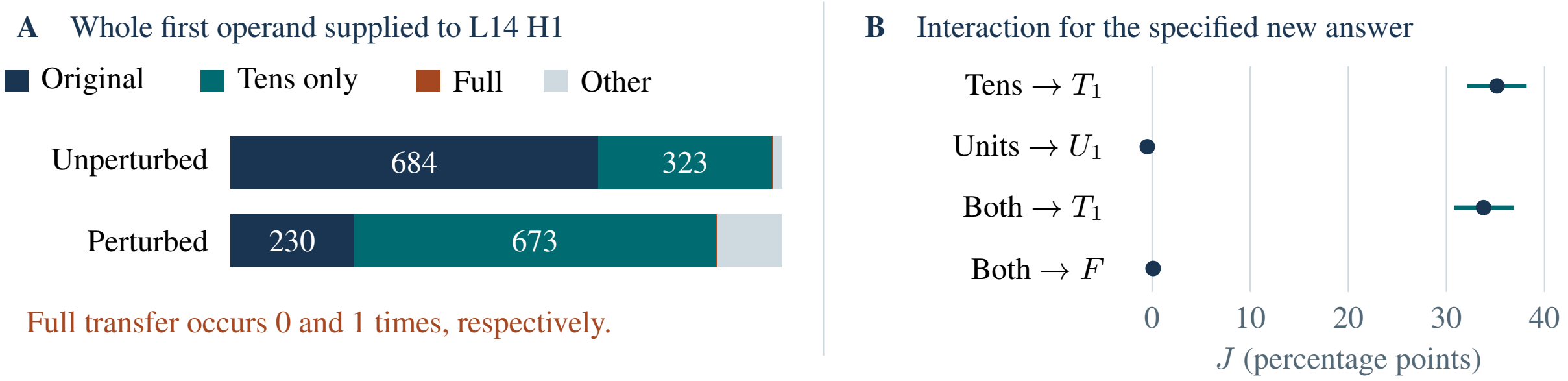

\subsection{An early query change amplifies tens transfer}
Earlier query interventions in Ouro produced 544 errors outside the eight combinations of the original numbers. Of these, 526 matched changing the first tens digit to that of the other row. We test this post hoc explanation on new boards with external donors.

For Ouro, we change only the pass-two L14 H1 query at the final prompt position to the query from a run asking for the other row. In passes three and four we optionally substitute donor values at the same head. Denote the mean exact hit for the designated new answer by $Y_{ij}$, with $i$ indexing the early perturbation and $j$ the late substitution. We estimate
\begin{equation}
J=(Y_{11}-Y_{10})-(Y_{01}-Y_{00}).
\end{equation}
A positive $J$ means the substitution increases the specified new answer's frequency more on the perturbed trajectory. Subtracting $Y_{10}$ accounts for cases in which the perturbation already produced that answer. We also calculate $J$ for the log probability difference between the new and original answers.

A second experiment holds the original task fixed and replaces the late query with the other request's query. Let $C_{ij}$ measure correctness on the original task, with $j$ now indexing this late block. The conditional extra loss is
\begin{equation}
K=(C_{10}-C_{11})-(C_{00}-C_{01}).
\end{equation}
$K$ asks how much a late block hurts after the earlier perturbation. $J$ asks which new information can change the answer. Both are properties of a particular intervention and target.

\begin{table}[t]
\caption{Ouro L14 H1. Each cell counts hits for the designated new answer out of 1,024. Columns follow the indices of $Y$. The first two rows substitute a single token of a full donor. The last row changes only the tens content and substitutes both tokens.}
\label{tab:j}
\centering\small
\begin{tabular}{@{}lrrrrr@{}}
\toprule
Target and read &00&10&01&11&$J$ (pp)\\
\midrule
$T_1$, tens token &0&4&313&677&35.16\\
$U_1$, units token &0&0&6&1&$-0.49$\\
$F$, both tokens &0&0&0&1&0.10\\
$T_1$, both tokens &0&4&314&677&35.06\\
\bottomrule
\end{tabular}
\end{table}

\paragraph{Single-head transfer.}

Table~\ref{tab:j} shows a 35.16 point interaction for the first tens token [32.13, 38.19]. The paired difference between the tens and units interactions is 35.64 points [32.52, 38.77]. Both survive Holm correction ($p<.001$). The tens interaction is positive for addition (29.69 points) and subtraction (40.63), and on the 1,017 groups where Ouro answers all ten natural prompts correctly (35.30). In an earlier exploratory dataset with zero-filled donor prompts it was 37.89 points [34.47, 41.31]. This agreement extends the effect to donors with ordinary numerical fillers.

The most informative outcome is hidden by the $F$ row. When both tokens of the new first number enter the perturbed read, \textbf{673 answers match the tens change alone, and one matches the full change}. The model retains the original answer on 230 groups. It is capable of answering naturally edited prompts with the full first number on 1,023 groups. Scoring this same two-token intervention against the tens target gives $J=33.79$ points [30.76, 36.91], versus 0.10 for the whole operand (post hoc contrast).

Changing only the donor's tens digit and changing both digits give the same parsed answer on 962 groups when we read both positions. Both yield the tens target on 653. A separate comparison with the \emph{single-token} tens read also gives 653 joint hits. Figure~\ref{fig:conditional} shows why specifying the scored target matters. Even the full target gains 2.16 nats [2.03, 2.29] relative to the original answer, although it wins only once. Several alternatives can gain when the original answer loses probability.

\begin{table}[t]
\caption{Conditional effects in points. For $J$, all late heads read the entire field from a donor whose numerical content changes as specified. For $K$, the late block targets the selected query set. $\Delta K$ is row minus operation.}
\label{tab:allj}
\centering\small
\begin{tabular}{@{}lrrrrr@{}}
\toprule
& $J_{T_1}$ & $J_{U_1}$ & $J_F$ & $J_{FS}$ & $\Delta K$\\
\midrule
Inkling & $-1.37$ & $-0.88$ & $-1.56$ & $-1.07$ & $-0.49$\\
Ouro & 34.77 & $-0.49$ & 0.10 & 0.10 & 34.96\\
Qwen & $-4.69$ & $-1.27$ & $-2.54$ & $-2.34$ & $-0.68$\\
\bottomrule
\end{tabular}
\end{table}

\paragraph{Across sites.}
Table~\ref{tab:allj} shows that the large positive interaction is specific to the tested Ouro site. For a late query block, the original answer wins 1,023 times without either intervention, 996 with only the early change, 798 with only the late block, and 413 with both. The block costs 225 hits on a clean trajectory and 583 after the early change. On operation edits it costs six in each case.

We also tried to equate the initial damage from row and operation edits. Both matches missed their tolerances on validation, and the estimated difference for an MLP intervention changed sign across doses (Appendix~\ref{app:dose}). We therefore fix the earlier intervention and control the strength of the later read directly.

\label{sec:equal}
\subsection{Does the answer track the donor?}
The earlier query comes from a run requesting the other row. On the board in Table~\ref{tab:targets}, that row begins with 63 and the donor with 61. Either could supply the digit 6. In a post hoc split of the shared boards, the tens-token interaction is 64.47 points [58.33, 70.61] when these digits agree ($n=228$) and 26.76 [23.49, 30.03] when they differ ($n=796$). The split is observational. It motivates varying the donor within each board.

On each of 1,024 new boards, two donors differ from one another and all four board numbers in both digit positions. We fix the recipient, early query change and late read. We read both positions with only the tens, only the units, or both digits changed.

With both digits changed, the answer matches the corresponding tens target in 1,229 of 2,048 trials, the other donor's tens target in one, and the whole-operand target in four. On \textbf{465 of 1,024 boards both answers follow their respective donors' tens digits}. No board yields both targets in reverse order. Reading the tens-only donor and the full donor gives the same parsed integer in 1,940 trials, including 1,201 hits for the tens target under both interventions. The fixed row alone cannot predict the switch.

\begin{table}[t]
\centering\small
\caption{Late reads in Ouro L14 H1 without injection. Mean attention weight $w$ and mean length $L$ of the weighted value difference for a single changed digit. We compute products before averaging over donors and boards.}
\label{tab:weights}
\begin{tabular}{@{}llrrrr@{}}
\toprule
Pass & Early query & $w_T$ & $w_U$ & $L_T$ & $L_U$\\
\midrule
3 & Original & .635 & .011 & 5.098 & .088\\
3 & Changed & .771 & .008 & 6.195 & .063\\
4 & Original & .568 & .061 & 4.618 & .506\\
4 & Changed & .667 & .095 & 5.447 & .802\\
\bottomrule
\end{tabular}
\end{table}

\subsection{What can attention weights explain?}
Could the weighted units signal simply be too small (Eq.~\ref{eq:value})? Before weighting, the mean lengths of the tens and units value differences are similar (8.01 and 8.44 in pass three, 8.17 and 8.25 in pass four). The head assigns far more weight to tens (Table~\ref{tab:weights}). Changing the early query also changes these weights.

For the full donor, the interaction $J$ scored against the tens target is 26.56 points. Fixing the entire attention row in both passes to its unperturbed, no-injection value leaves 18.51 points [16.50, 20.56]. Swapping the two positions' weights in each early condition's no-injection row reduces $J$ to 1.32 points and yields zero units hits after perturbation. Each comparison includes its own no-injection control. Swapping affects the underlying read as well as the donor contribution.

\begin{table}[t]
\centering\small
\caption{Same receiving head, different directions. Each count scores the corresponding digit target out of 2,048 trials after the early query change. The top rows read both positions with one digit changed. The bottom rows rescale a single position's value difference. $\mathcal S$ measures donor selectivity in nats.}
\label{tab:strength}
\begin{tabular}{@{}lrrrr@{}}
\toprule
 &\multicolumn{2}{c}{Exact hits}&\multicolumn{2}{c}{Selectivity}\\
\cmidrule(lr){2-3}\cmidrule(l){4-5}
Read or length & Tens & Units & $\mathcal S_T$ & $\mathcal S_U$\\
\midrule
Original weights &1,241&6&5.336&.057\\
Fixed weights &1,030&4&4.469&.025\\
Swapped weights &149&0&.170&$-.005$\\
\midrule
Units length &1&6&.003&.056\\
$0.25\times$ tens length &1&0&.140&$-.0002$\\
$0.50\times$ tens length &48&1&1.108&$-.0004$\\
Tens length &\textbf{1,170}&\textbf{0}&5.086&.007\\
After projection &1,167&0&5.077&.002\\
\bottomrule
\end{tabular}
\end{table}

\subsection{Matching the size of the injected change}
For digit $j\in\{T,U\}$, let $d_j$ be the value difference at that position when only digit $j$ changes. The change to the head output before projection is
\begin{equation}
\Delta z_j(\ell)=\ell\,d_j/\|d_j\|_2 .
\end{equation}
For each board, pass and early condition, we use the same length $\ell$ for both directions and donors. The high setting averages $w_T\|d_T\|_2$ over the two donors on the trajectory without injection. The low setting uses units instead. We also match lengths after applying the head's output projection (Appendix~\ref{app:equal}).

To detect changes that fall short of a greedy switch, we compare the two donors' targets directly. Let $p_i$ denote the answer probability under donor $i$ and $y_i$ its digit target. Our score is
\begin{equation}
\mathcal S=\tfrac12\bigg(\log\frac{p_1(y_1)}{p_1(y_2)}
+\log\frac{p_2(y_2)}{p_2(y_1)}\bigg).
\end{equation}
A fixed preference for either answer cancels.

At the low setting, neither direction reliably changes the answer (Table~\ref{tab:strength}). At the high setting, the tens advantage is \textbf{57.13 points} [54.59, 59.57] and 5.080 nats [4.963, 5.197] in $\mathcal S$. Matching after projection gives 56.98 points [54.49, 59.42] (all three Holm $p<.001$). High-strength units selectivity exceeds that of random directions by only 0.005 nats [$-0.016$, 0.027]. The unscaled units read has a small positive score, so zero high-strength hits cannot establish that units information is absent. This comparison concerns the prompt end.

\paragraph{Does the interaction survive matching?}
Reanalyzing these paired donors, the high-length tens hits rise from 619 to 1,170 with the early query change, against no-injection counts of one and zero. Units hits fall from two to zero against zero in both baselines. Thus $J_T=26.95$ and $J_U=-0.10$ points, a difference of 27.05 [24.76, 29.44]. Here the length is matched within each early state. We next hold the vector fixed across states as well.

\subsection{Moving the intervention by one token}
\label{sec:timing}

Ouro generates 72 as two tokens, \texttt{7} then \texttt{2} (IDs 39 and 34), followed by a boundary. All local reads so far occur before the first digit. In an exploratory subset of 438 paired boards, the original and both units targets share the same first digit. Natural units edits give $\mathcal S=7.497$ nats, versus $-0.023$ for the matched units vector at the prompt end. The common first digit cancels in each log ratio. Would the same vector matter when the model predicts the second digit?

\begin{table}[t]
\centering\small
\caption{Units transfer on 512 new boards with two donors each. P predicts the first digit, D the second, and P+D intervenes twice. Fixed and free count exact units targets with a forced or freely generated first digit. The last columns report mean target probability given the correct first digit and selectivity in nats.}
\label{tab:timing}
\begin{tabular}{@{}lrrrr@{}}
\toprule
Intervention & Fixed & Free & Prob. & $\mathcal S_U$\\
\midrule
No injection &0&0&.001&0\\
Units vector, P &1&0&.003&$-.023$\\
Units vector, D &\textbf{440}&\textbf{428}&.410&3.808\\
Units vector, P+D &413&301&.366&3.399\\
Tens vector, D &16&16&.017&$-.109$\\
Random vector, D &1&1&.001&.009\\
\midrule
Local weights, P &0&0&.001&.013\\
Local weights, D &636&620&.589&5.062\\
Local weights, P+D &650&631&.596&5.083\\
Natural units edit &1,024&1,024&.992&7.598\\
\bottomrule
\end{tabular}
\end{table}

On 512 new boards satisfying this constraint, we construct one units vector per pass and donor at the clean prompt-end tens length. We add it at the prompt end (P), at the first answer token (D), or at both. The early query change occurs only at the prompt end. We score the second digit given the common correct prefix and also allow free generation.

Moving the vector from P to D increases fixed-prefix hits by \textbf{42.87 points} [39.06, 46.78] and selectivity by 3.831 nats [3.597, 4.063] (both Holm $p<.001$). Free hits rise from 0 to 428 (Table~\ref{tab:timing}).

\paragraph{Early query interaction.}
At P, free tens hits rise from 323 to 483 with the early query change ($J=15.63$ points [13.09, 18.16]). At D, fixed-prefix units hits rise from 81 to 440 ($J=35.06$ [31.35, 38.87]). With free generation they rise from 81 to 428 ($J=33.89$ [30.27, 37.70]). All corresponding no-injection counts are zero. The D interactions are post hoc.

\paragraph{Why can a second injection hurt?}
Adding P to D loses 137 free units hits and gains ten. In 122 of the losses the first digit changes, making the units target unreachable. Even with that digit fixed, adding P loses 38 hits and gains 11. Of the 38 losses, 35 revert to the original answer. The first digit explains much of the drop, but the earlier intervention also affects the continuation (Appendix~\ref{app:timing}).

\paragraph{When do the two reads combine?}
With the head's own weights, pass-three attention on tens and units shifts from $(.772,.014)$ at P to $(.003,.773)$ at D. Reading both values of a full donor yields 616 tens-only answers at P and 620 units-only answers at D. Neither step alone yields a whole-operand hit. Together they yield \textbf{540 of 1,024} in free generation. Where both separate reads hit their respective digit targets, the joint read matches the whole operand in 408/449 trials (90.87\%), versus 132/575 (22.96\%) elsewhere (Figure~\ref{fig:joint}). This post hoc split conditions on outcomes. It is consistent with composing digit edits and cannot establish operand reconstruction.

\section{Can a fixed answer shift explain transfer?}
\label{sec:mult}
Consider changing the tens digit of 23 from 2 to 3. In a sum, increasing the first operand by 10 always increases the answer by 10. In $23\times 2=46$, using 33 in the computation gives 66, a fixed offset gives 56, and overwriting the answer's tens digit with 3 gives 36. These three alternatives now disagree.

\subsection{Predictions and design}
Let $a$ be a two-digit number, $u$ the donor, $\delta=t(a,u)-a$, and $y=ma$. We compare
\begin{align}
y_{\rm mult}&=m(a+\delta), \\
y_{\rm shift}&=y+\delta, \\
y_{\rm edit}&=100\lfloor y/100\rfloor +10\lfloor u/10\rfloor+(y\bmod 10).
\end{align}
The last rule overwrites one output digit, keeping the hundreds and units digits fixed. Each group uses the same $a,u$ for $m\in\{2,3,4,5\}$. We vary the first number across splits. The 512 validation groups contain 64 distinct first numbers, each paired with all eight alternative nonzero tens digits. These are 256 distinct multiplication expressions, repeated with different donor digits and contexts.

We test the historical Ouro head directly, with the pass-two perturbation and subsequent tens-token substitution. A bounded search over three other heads finds no hits on discovery problems. We also run wider interventions to test whether the task is susceptible to the new digit elsewhere. For each rival target we measure the increase in the difference between multiplier and rival hits, relative to the same early perturbation without a value substitution. We average over four multipliers before resampling. Coincident predictions contribute zero to their pairwise hit difference.

\begin{table}[t]
\caption{Multiplication. Of 2,048 trials, 1,584 distinguish the original answer, multiplier response, fixed shift and direct digit edit. Counts below use these 1,584 only. All rows include the early perturbation. Wide reads use all heads in layers 10--20.}
\label{tab:mult}
\centering\small
\begin{tabular}{@{}lrrrr@{}}
\toprule
Read & Original & Mult. & Shift & Edit\\
\midrule
H1, passes 3--4 &1,384&36&1&0\\
Wide, passes 1--4 &900&221&2&1\\
\bottomrule
\end{tabular}
\end{table}

\subsection{A small directional effect}
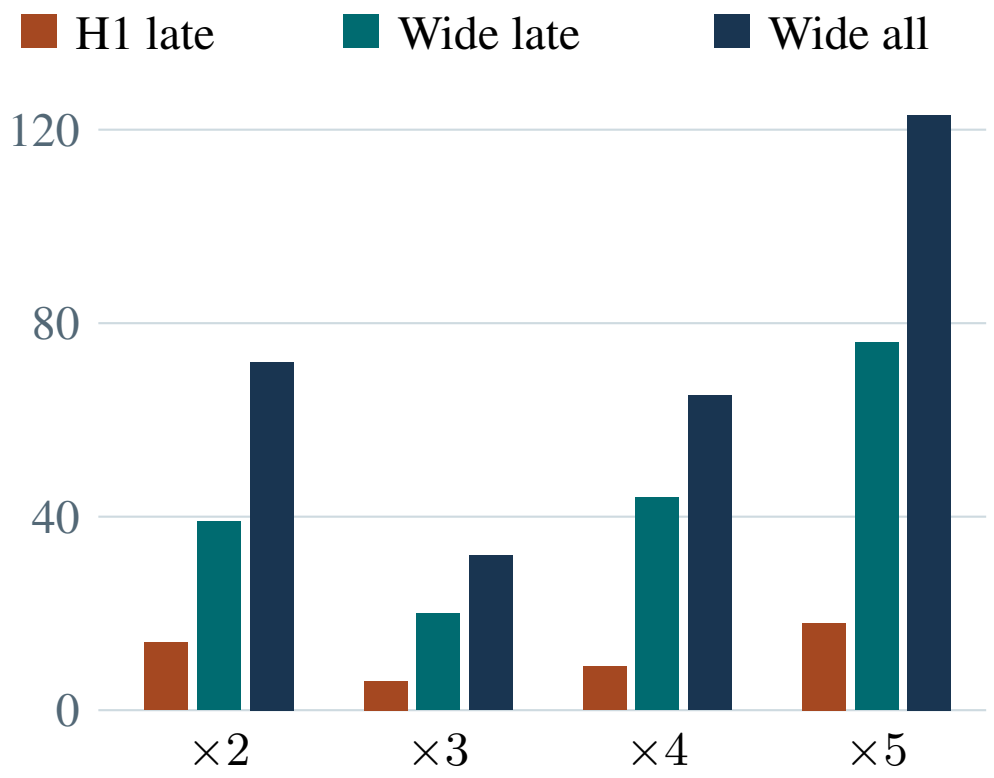
\begin{figure}[t]
\centering
\begin{tikzpicture}[font=\footnotesize,x=1.45cm,y=.032cm]
\foreach \h in {0,40,80,120}{
\draw[grid] (.45,\h)--(4.5,\h);
\node[anchor=east,muted] at (.45,\h){\h};}
\foreach \x/\a/\b/\c in {1/14/39/72,2/6/20/32,3/9/44/65,4/18/76/123}{
\fill[oper] (\x-.34,0) rectangle (\x-.14,\a);
\fill[route] (\x-.1,0) rectangle (\x+.1,\b);
\fill[ink] (\x+.14,0) rectangle (\x+.34,\c);
\pgfmathtruncatemacro{\mult}{\x+1}\node[below] at (\x,-1){$\times\mult$};}
\foreach \x/\col/\lab in {.1/oper/H1 late,1.57/route/Wide late,3.26/ink/Wide all}{
\fill[\col] (\x,137) rectangle (\x+.16,144);
\node[right] at (\x+.16,140){\lab};}
\end{tikzpicture}
\caption{Hits for $m(a+\delta)$ out of 512 groups per multiplier. The same groups contribute to all four clusters. Wide reads cover all heads in L10--20. Absolute success varies nonmonotonically with the multiplier.}
\label{fig:mult}
\end{figure}

Ouro solves 2,047/2,048 unmodified multiplications. After the single-head intervention, 1,792 answers still match the original product. The multiplier target wins 47 times (2.29\%) and the shift target once. Among the 1,584 trials with four distinct predictions, the corresponding counts are \textbf{36 (2.27\%) and one} (Table~\ref{tab:mult}). Neither wins without the new value on the perturbed trajectory. The net preference is 2.25 points [1.61, 2.93] over the shift and 3.32 points [2.54, 4.20] over the edit. Direct edits can agree with the original product. This explains why raw edit hits are frequent even at baseline. The 2.25-point contrast uses all 2,048 trials.

The corresponding gains in complete-answer log probability differences are 1.052 [0.949, 1.159] and 1.268 [1.155, 1.385] nats. All four contrasts survive Holm correction ($p<.001$), including when clustering by first number. The first-number-clustered interval for the hit advantage over the shift is [1.51, 3.03] points. The effect falls well below the prespecified ten-point criterion for strong transfer. No group gives all four multiplier targets at this head.

\paragraph{Path and scope controls.}
Replacing the units position, a neighboring position, or a different head yields zero multiplier targets each. Replaying the corresponding no-injection MLP updates at layers 15--23 of passes three and four reduces the 47 hits to one. This establishes dependence on downstream updates, which could also implement answer editing. Widening the substitution to all heads at layers 10--20 in the last two passes yields 179 hits. Using those layers in all four passes yields 292 (Figure~\ref{fig:mult}). The latter intervention begins before the perturbation and changes many more reads.

For a complementary test, we regress $(\widehat y-y)/\delta$ on $m$ within each group. Both recomputation and adding $m\delta$ predict slope one. A fixed shift and an unchanged answer both predict zero. Among groups with four parsed outputs the average slope is 0.059 [$-0.009$, 0.127] for the single head and 0.544 [0.456, 0.634] for the four-pass wide intervention. The wider intervention produces a clearer dependence on the multiplier. An output rule that adds $m\delta$ remains observationally equivalent to recomputation.

\section{Related work}
\paragraph{Arithmetic representations.}
Causal mediation studies locate arithmetic computations in language models \citep{stolfo}. Related work separates operation planning from operand binding \citep{qu}, identifies digit-specific circuits \citep{digits}, and shows that tokenization affects accuracy \citep{token}. \citet{yan} localizes late result writing in three-digit addition and edits digit directions at the final token. The same numerical target can arise from an earlier input change. Our multiplier test separates two such predictions and also exposes the limits of this distinction. Heuristics can produce structured arithmetic responses \citep{nikankin}.

\paragraph{Routing and compensation.}
Recurrent depth permits repeated use of the same parameters \citep{universal,geiping}. \citet{mu} transplant queries between passes in Ouro to study two-hop retrieval. \citet{li} study feature removal and subsequent recovery across iterations. The Hydra effect \citep{hydra}, conditional co-ablation \citep{coax}, and dose-dependent counterweights \citep{dose} all motivate care in interpreting compensation. We ask which externally supplied value can change the answer after an earlier perturbation. As in work on causal abstraction and patching metrics \citep{geiger,zhang}, the predicted counterfactual and the choice of readout both matter.

\section{Discussion and conclusion}
At the prompt end, a whole-number substitution in Ouro frequently produces a tens edit. One token later, the same donor can produce a units edit. The change in attention weights is substantial, yet moving an identical vector also changes the result. Both the information read and what the receiving computation does with it depend on the step.

Moving to the second step changes the sequence position, the visible answer prefix and the downstream computation together. We cannot separate their contributions. The first digit is already committed by that point, so a late intervention cannot change it. This is why our primary comparison follows the \emph{same units target} across steps. Our boards include carries and borrows, but neither units edit changes whether one occurs. When an edit would change the first answer digit, the fixed-prefix comparison no longer applies.

The model comparison has three limits. First, the sites were chosen using prior results, with different selection histories. Second, head counts, prompts and remaining computation differ. In particular, two passes of a shared layer and one visit to a feedforward layer have different costs. Third, the shared task constrains the answer range and favors smaller second operands. Our evidence concerns three checkpoints, two templates and a narrow arithmetic distribution. It cannot establish a causal advantage of parameter sharing or universal operand slots.

The two-step result admits a simple explanation in which each read helps write one output digit. The multiplication results provide limited evidence against a fixed shift but leave multiplier-dependent editing viable. A claim of operand routing therefore needs both a specified read schedule and a test that separates the proposed computation from plausible ways of editing the answer.

\section*{Impact Statement}
This research uses synthetic arithmetic problems and no personal data. Its interventions can induce incorrect numerical answers while leaving the visible question intact. The tests may help diagnose silent mixing of records in a model's response. They provide no guarantee that a model reads the intended values in applications such as accounting.

\section*{AI Disclosure Statement}
OpenAI Codex agents assisted with developing hypotheses, designing interventions, writing and running experimental code, generating synthetic data through seeded programs, analyzing results, searching the literature, interpreting findings, and drafting and typesetting this paper and its figures. The evaluated models generated the recorded predictions. Integer arithmetic and deterministic parsing supplied labels and scores. Checks included replaying unchanged states, verifying input and record hashes, comparing candidate scores against separate forward passes, and recomputing statistics from per-problem records. AI assistance extended to verification, so agreement between scripts may retain shared errors.

\bibliography{references}
\bibliographystyle{icml2027}
\clearpage
\appendix
\onecolumn
\section{Intervention sites and scoring}
\label{app:sites}
\begin{table}[htbp]
\centering
\caption{Fixed sites in the shared experiment. Query and KV counts are per layer. Remaining depth counts complete layer visits following the early perturbation. Positions, layers and heads start at zero. Passes start at one.}
\begin{tabular}{@{}lrrrrll@{}}
\toprule
Checkpoint & Q/KV & Tokens per number & Passes & Remaining & Early query & Late query\\
\midrule
Inkling variant &24/8 &1&4&30& L17, pass 2 & L17, pass 4\\
Ouro-2.6B &16/16 &2&4&129& L14, pass 2 & L14, passes 3--4\\
Qwen3-4B &32/8 &2&1&15& L20 & L23\\
\bottomrule
\end{tabular}
\end{table}

\paragraph{Model revisions.}
We use the following checkpoints and revisions.
\begin{itemize}
\small
\item \texttt{thinkingmachines/TML-d24-varloop-research}, \texttt{422ff4f8301c1e26ffbc3ec999a16f4bb450e78c}.
\item \texttt{ByteDance/Ouro-2.6B}, \texttt{1ed04250da1a9936042725d302e81c8fa2ab5abd}.
\item \texttt{Qwen/Qwen3-4B-Instruct-2507}, \texttt{cdbee75f17c01a7cc42f958dc650907174af0554}.
\end{itemize}
We run inference on NVIDIA H200 GPUs. Inkling uses its native implementation with separate per-pass caches. Its late local intervention temporarily changes the post-convolution values for the weighted sum, restores the cache, and retains the selected final-position heads with the native gates. Qwen shares each value among four queries. In a local read we patch the output of selected queries only. In a cache intervention the changed value can affect every query with access to it. Ouro has a separate value for each query head. Its runs use BF16 eager attention with Transformers 4.55.0. No training or weight modification is involved.

\paragraph{Head selection.}
Inkling's early and late source blocks use heads 10, 23, 21, 8, 1, 9, 2 and 11, inherited from earlier retrieval experiments. Qwen's early block uses heads 28 and 2, and the late block uses 5, 30, 4, 31, 29 and 7. Ouro uses H1 at both sites. A block copies the reference query for the corresponding layer and visit. The default value substitution in Table~\ref{tab:main} uses every late head, irrespective of which heads are blocked in the query experiments. Single-head controls take the first listed late head. The intermediate groups contain six, four and six heads in Inkling, Ouro and Qwen. Ouro's four are 1, 3, 7 and 8. These counts do not equalize computation or covered KV groups.

A separate, bounded Ouro discovery comparison considered H3, H5, H7 and H8. All four gave zero perturbed tens targets on 128 discovery groups and H3 was retained by the fixed tie rule. In multiplication, H7, H8 and H5 likewise all scored zero across 512 discovery multiplications. We keep the tie winner separate from the historical head. The prior selection of H1 limits conclusions about how frequent its behavior is.

\paragraph{Prompts.}
Figure~\ref{fig:example} shows the first timing validation board (0000), chosen to illustrate successful transfer. The question after the demonstrations is
\begin{quote}\ttfamily
Pair A: 66 and 11.\\
Pair B: 44 and 22.\\[3pt]
Give the sum for pair A. Reply with one integer.
\end{quote}
Donors replace row A with $(75,13)$ and $(50,13)$, keeping B fixed. Their sums are 88 and 63. The earlier query comes from a request for B on the original board. Table~\ref{tab:targets} uses a separate shared board.

Inkling uses a chat prompt ending with \emph{The answer is} followed by a space. Ouro and Qwen use two demonstrations, a difference $36-11=25$ and a sum $55+24=79$, followed by the test question and an answer prefix. The shared greedy budgets are three tokens for Inkling, three for Ouro and five for Qwen, including the boundary check. Candidate scores exclude the boundary. For Ouro the greedy branch and candidate branches share prefill keys and values. Branch-specific attention masks prevent candidates from attending to each other. The shared experiment intervenes only at the prompt end. Section~\ref{sec:timing} explicitly adds a read at the first answer token.

\section{Group construction and inference}
We generate 16 engineering, 64 pilot, 128 discovery and 1,024 validation groups, using seeds 2026122011 through 2026122014. The six binary factors cycle every 64 groups. The original first numbers and first donor number are sampled without replacement from 40--79, and their second-number counterparts from 10--45, before rejection. For addition the carry flag is the event that the units sum is at least ten. For subtraction the borrow flag is the event that the first units digit is smaller than the second.

We require all four original numbers and six numerical edits to be distinct. We exclude repeated four-number multisets across recipient and donor boards and those in the historical exclusion list. We require eight distinct positive two-digit answers for the original two rows under either sign and either choice of source for each operand. For each numerical role, the three donor boards have a common random filler context disjoint from the original numbers and six edits. The mathematical answer of each donor must be a two-digit integer outside the ten main targets. These filters use arithmetic alone. They alter the operand distribution, particularly the range of leading digits in the second operand.

\begin{table}[htbp]
\centering
\caption{Unmodified accuracy and greedy output diagnostics. Each natural column has denominator 1,024. Joint requires every one of four recipient requests and six donor prompts to be correct. Limits count all conditions, whose numbers differ by model.}
\begin{tabular}{@{}lrrrrrrr@{}}
\toprule
 &Reference &Row edit &Sign edit &Both edits &Joint &Arms per group &Limits\\
\midrule
Inkling &1015&1018&1019&1020&982&83&397\\
Ouro &1023&1023&1024&1023&1017&122&20\\
Qwen &1021&1022&1021&1023&999&80&0\\
\bottomrule
\end{tabular}
\end{table}

\paragraph{Reference and recipient.}
The row-edited request is the main recipient. The reference asks for the other row using the same sign. The sign-edited request changes only the reference operation. The row and sign blocks each copy queries from the reference into the corresponding edited request. Thus the sign block and the opposite-sign candidate $O'$ in Table~\ref{tab:targets} refer to different rows.

\paragraph{Inference.}
For cross-model analyses we use 10,000 multinomial resamples with seed 26202. We compare the absolute centered bootstrap deviation with the absolute observed effect, with a plus-one correction. For the focal Ouro and multiplication analyses we use paired group sign flips and percentile bootstrap intervals with seed 810233 and 10,000 draws each. Tests of the focal head form one Holm family comprising the tens, units and whole-first interactions and the tens-minus-units difference. The multiplication family contains two rivals crossed with two metrics. The two dose choices crossed with three blocks form a separate family. We make no adjustment across the entire history of exploratory experiments. A zero observed count does not imply a zero population rate.

For Inkling and Qwen, the primary transfer family includes whole minus tens for each role, joint transfer minus baseline, and the shared-cache minus single-query joint contrast. Cross-model tests compare Qwen with Inkling on the first-role difference, joint transfer, the difference in $K$ between requests, and $J$ for the first number. The Qwen-minus-Inkling difference in whole minus tens for the first role is $-28.22$ points [$-33.20,-23.24$], opposite to the predicted direction. Neither the difference in $K$ contrasts nor the difference in $J$ for the whole first number passes correction. Within-model cache versus all-head and repeated versus single-pass intervals are descriptive.

\paragraph{Numerical checks.}
Empty hooks, self substitutions and intervention timing were checked on engineering cases. In Inkling and Qwen, changing other examples at fixed batch shape leaves all 326 tested anchor conditions unchanged. Changing batch size alters 25/1,232 and 11/1,184 nonrandom greedy choices, respectively. The original sharding is retained. Ouro's self substitutions preserve greedy answers, with small candidate-score differences in the multiplication runs (maximum about 0.208 nats). The multiplication branch check against separate forwards has maximum error below 0.078 nats on four signed and unsigned candidates. These checks cannot guarantee numerical identity across kernels or batch shapes.

\section{Paired donors and matched interventions}
\label{app:equal}
\paragraph{Inputs.}
The follow-up uses separate engineering, pilot, discovery and validation splits of 16, 64, 128 and 1,024 boards (seed 821621). We kept L14 H1 and the pass schedule fixed. For each board the requested pair is $(a,b)$ and the other pair is $(c,d)$. We sample distinct $a,c$ from 40--79 and distinct $b,d,h$ from 10--28. The two donors use different tens digits from 4--8 and different units digits from 0--9, excluding all corresponding digits on the board. For each donor $u$, form $t(a,u)$, $e(a,u)$ and $u$. Each of these six edits appears once with partner $h$ for value extraction and once with $b$ for a natural control. The other row stays fixed. The donor partner follows the extracted positions. We verified identical prefix values with either partner.

We require 15 distinct positive two-digit answers, comprising the original answer, six edited answers with $b$, the other row's answer, the sign reversal and six donor answers with $h$. All 13,312 validation boards including edits have distinct four-number multisets. There are 724 distinct signed recipient expressions. In 141 validation cases the expression also occurs in the preliminary splits. Clustering by expression gives a descriptive interval of [54.35, 59.83] points for the high-strength hit difference (10,000 resamples, seed 821623).

\paragraph{Implementation.}
In each late pass we add the weighted difference at the final prompt position to the existing head output. To clamp weights we instead recompute that head output with the entire reference attention row and current values, then apply the corresponding donor change. The swapped condition uses the no-injection weights for the same early state with the two selected weights exchanged. Under swapping, 116 perturbed trials hit the tens target without injection and 136 with the full donor. The small interaction accounts for this high baseline. In the length test we keep the baseline output on the current trajectory. The fourth pass can still respond to the intervention in the third.

Write $P$ for the block of the output projection acting on this head. The projection control adds $\ell_P d_j/\|P d_j\|_2$ before projection, with $\ell_P$ the two-donor mean of $w_T\|P d_T\|_2$. We measure the realized change after BF16 writeback, using a floating-point projection of the head difference alone. In both perturbed passes, the mean absolute difference between matched lengths is below 0.034\% of the mean target for both high settings. Very small updates can round to zero. Independent random directions use normalized Gaussian vectors with seeds derived from 821622 and board ID. The same directions are reused across early conditions.

\begin{table}[htbp]
\centering\small
\caption{The six prespecified paired comparisons on the new boards. Hit differences are in percentage points and selectivity differences in nats. Intervals are individual percentile intervals. Holm correction covers all six tests.}
\label{tab:family}
\begin{tabular}{@{}lrrr@{}}
\toprule
Comparison & Difference & 95\% interval & Holm $p$\\
\midrule
High, tens minus units hits &57.13&[54.59, 59.57]&.0006\\
High, tens minus units selectivity &5.080&[4.963, 5.197]&.0006\\
Units hits, high minus original weights &$-0.29$&[$-0.54$, $-0.10$]&.0580\\
Units selectivity, high minus random &.005&[$-.016$, .027]&.6091\\
Projected, tens minus units hits &56.98&[54.49, 59.42]&.0006\\
Tens selectivity, high minus random &5.095&[4.980, 5.210]&.0006\\
\bottomrule
\end{tabular}
\end{table}

\paragraph{Inference and checks.}
We froze the design and analysis locally before validation. We averaged over the two donors per board and used 10,000 paired bootstrap draws and 10,000 two-sided sign flips (seed 810233). A strong tens advantage required at least ten points in both length comparisons, positive high-strength selectivity advantages over units and random, and significance for all four tests. Units rescue required a ten-point gain over the original units read and a positive selectivity advantage over random, both significant. Only the tens criterion passed. The high-strength tens hit rate is 66.50\% for addition and 47.75\% for subtraction. It is 57.20\% on the 1,021 boards with correct recipient and six donor answers. Units hits remain zero in each subset.

On 624 boards the two units targets have the same first output digit. Its log probability therefore cancels within each ratio. In this descriptive subset, natural units edits give $\mathcal S=7.481$ nats and the high-strength units intervention gives $-0.016$. Across all boards, 1,732 of 2,048 high-strength units trials retain the original answer. Amplifying the units-position change from a donor with both digits changed gives zero units hits and 24 tens hits. Natural edits of the units digit succeed on all 2,048 trials.

Two-board batches changed some engineering outputs relative to single-board batches. We discarded that run and used one board with 112 conditions per batch. Permuting intervention order preserved all recorded scores and predictions on the 16 engineering boards. The 114,688 validation records include 858 missing boundaries and no parse errors. Among parsed integers, 5,809 fall outside the 15 candidates. All trials remain in the denominator.

\section{Interventions during answer generation}
\label{app:timing}
\paragraph{Design.}
We used 16 engineering, 64 pilot, 128 discovery and 512 validation boards (seed 821697). We added the paired study's four-number multisets to the exclusions and required the original and both units targets to share a first digit. The validation set includes 395 distinct signed recipient expressions. Each of four strata contains 128 boards, covering addition with and without a carry and subtraction with and without a borrow. The shared first digit requires the two units edits to preserve the original carry or borrow status. For 319 boards the expression occurs in either the preceding paired validation set or the current preliminary splits. An exploratory bootstrap over expressions yields [38.70, 46.98] points for the D minus P difference in units hits.

We reused each pass's donor prefix values in both steps, verifying their equality in the cache. The early query change is confined to pass two at the last prompt position. In passes three and four the fixed-length arms always use the unperturbed prompt-end reference for the length, including after the early change. We reuse each FP32 vector across steps and early states. Mean absolute length error after BF16 writeback is below 0.027\% of mean target length. The full-donor fixed control normalizes the sum of the two changes weighted at the clean prompt end. Each random direction uses an independent normalized Gaussian vector per donor and pass (seed 821698 combined with the board ID). P+D applies the full dose twice. In the local-weight conditions each read uses the attention weights of its own trajectory.

\paragraph{Scoring and controls.}
At the second step one masked branch per possible first digit computes all continuations with that prefix. We evaluate the correct and greedy prefix, including a non-digit fallback for free generation. Separate boundary checks attend only to their own prefix and continuation. We score complete integers and compute $\mathcal S_U$ from conditional log probabilities of the candidate units. All natural units edits succeed. On 510 boards with all natural prompts correct, moving the units vector from P to D raises hits from 1 to 438 of 1,020. On all boards D yields 225 of 512 for addition and 215 for subtraction. Both donors succeed on 183 of 512 boards. Under the full donor with current weights, P+D yields 313 whole matches without the early change and 540 with it. After the change, pass-four no-injection weights on tens and units are $(.688,.080)$ at P and $(.006,.747)$ at D.

\begin{table}[htbp]
\centering\small
\caption{Prespecified timing comparisons. Units outcomes use a fixed first digit. Interactions use free generation. Hit effects are in percentage points and selectivity in nats. All seven Holm-adjusted $p$ values are .0007.}
\label{tab:timingfamily}
\begin{tabular}{@{}lrr@{}}
\toprule
Comparison & Estimate & 95\% interval\\
\midrule
Units hits, D minus P &42.87&[39.06, 46.78]\\
Units selectivity, D minus P &3.831&[3.597, 4.063]\\
Units selectivity, D minus random at D &3.800&[3.566, 4.030]\\
Units hits, P+D minus P &40.23&[36.43, 44.14]\\
Units selectivity, P+D minus P &3.422&[3.214, 3.631]\\
Tens interaction at P &15.63&[13.09, 18.16]\\
Tens minus units interaction at P &15.63&[13.09, 18.16]\\
\bottomrule
\end{tabular}
\end{table}

We froze the timing analysis separately. We averaged the two donors per board and used 10,000 percentile resamples and two-sided sign flips (seed 810233). Our criterion required a gain of at least ten points for D over P and positive, significant results on the first three comparisons. In the first engineering run duplicated copies of the same prefix had numerically different logits, so we discarded it and shared each prefix computation. Reordering conditions preserved all recorded outputs on 16 engineering boards. When the first digits coincide, both generation modes yield identical token sequences. Of 51,200 records per mode, 77 free and 27 fixed outputs lacked a boundary and counted as failures.

\paragraph{Post hoc analyses.}
The following intervals are descriptive, outside the seven prespecified tests. We pair conditions within each donor trial, average the two trials per board and bootstrap boards 10,000 times (seed 810233). For the D interaction the four counts in $00,10,01,11$ order are $(0,0,81,440)$ with the first digit fixed and $(0,0,81,428)$ with free generation. Comparing like scoring rules, the free units interaction at D exceeds the free tens interaction at P by 18.26 points [14.26, 22.17]. This contrast varies both digit and step.

\paragraph{Expression overlap.}
We identify a recipient expression by its ordered operands and operation. Excluding boards whose expression occurs in the preceding paired validation set or the timing engineering, pilot or discovery sets leaves 193 boards representing 147 distinct expressions. On their 386 donor trials, fixed-prefix units hits rise from 1 at P to 160 at D, a gain of 41.19 points [34.72, 47.67]. Free hits rise from 0 to 157, a gain of 40.67 points [34.46, 47.15]. This check covers the specified earlier sets only.

\begin{table}[htbp]
\centering\small
\caption{Paired transitions for the same units vector after the early query change. Each row partitions 1,024 trials by whether D and P+D hit the units target. The last column gives the net change in percentage points and its paired 95\% interval.}
\label{tab:transitions}
\begin{tabular}{@{}lrrrrr@{}}
\toprule
First digit & Both hit & D only & P+D only & Neither & P+D minus D\\
\midrule
Fixed &402&38&11&573&$-2.64$ [$-4.00,-1.27$]\\
Free &291&137&10&586&$-12.40$ [$-15.04,-9.86$]\\
\bottomrule
\end{tabular}
\end{table}

\paragraph{Where do the lost hits go?}
Table~\ref{tab:transitions} compares trials with and without the additional read at P. The first token agrees between P and P+D on all 1,024 trials. Adding P to D changes the first token in 155 trials and lowers correct first digits from 1,002 to 855. Among the 137 lost free hits, 122 have an incorrect first token. Of those, 11 give the whole-operand target, 104 another integer and seven lack a boundary. The remaining 15 return the original answer. With the prefix fixed, 35 of 38 losses give the original answer, one gives the other donor's units target and two give other integers. Units selectivity falls by 0.409 nats [0.320, 0.499]. P can therefore affect the second prediction even when the supplied first digit is identical.

\begin{figure}[htbp]
\centering
\begin{tikzpicture}[x=.088cm,y=.62cm,font=\small]
\foreach \i in {0,25,50,75,100}{
\draw[grid] (\i,.6)--(\i,3.1);
\node[below,muted] at (\i,.56) {\i\%};}
\node[anchor=east] at (-2,2.5) {Both single reads hit};
\node[anchor=east] at (-2,1.25) {At least one misses};
\fill[route] (0,2.23) rectangle (90.87,2.77);
\fill[ink] (0,.98) rectangle (22.96,1.52);
\node[anchor=west] at (102,2.5) {408/449 (90.87\%)};
\node[anchor=west] at (102,1.25) {132/575 (22.96\%)};
\end{tikzpicture}
\caption{Whole-operand hits when reading a full donor at both steps. We group trials by whether P alone produces the tens target and D alone the units target. These groups are defined by the observed answers, so the difference describes an association.}
\label{fig:joint}
\end{figure}
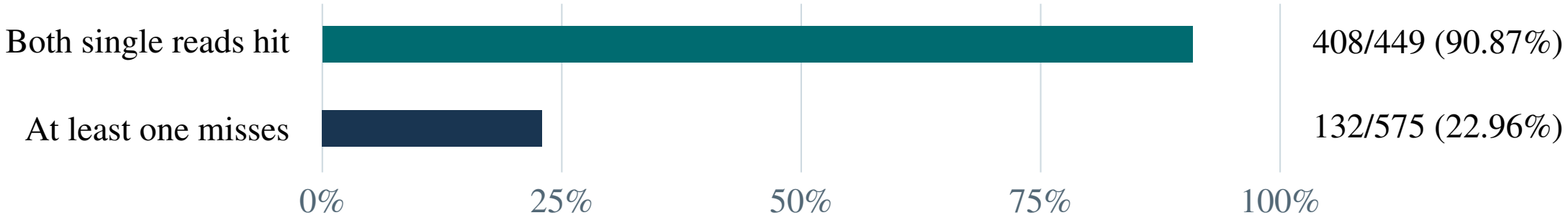

\paragraph{Full donors.}
For the separate full-donor analysis in Section~\ref{sec:timing}, we use each step's own weights. Figure~\ref{fig:joint} groups joint outcomes by the two single reads. Of the 540 whole matches, 408 also have both single-step hits. Repeating the same rescaled prompt-end full-donor vector at both steps instead produces 20 whole matches. This control changes both direction and magnitude relative to the local reads.

\section{Earlier composition experiments}
\label{app:old}
Inkling runs three passes with a single-token readout in the motivating experiments. The eight predictions vary the sign and the two operand sources independently. Complementary query subsets produced the two mixed-source answers on 186 and 244 of 256 trials, respectively. Each of the 128 numerical groups used for the edit test contributes one two-row question and one account-balance question. We restore the content query after projection and before clipping. The relative-position branch is left alone. The two subsets are $\{10,23,21,8\}$ and $\{1,9,2,11\}$. Their discovery used earlier changes to operand positions on different numbers. Replay in the converse direction yields the intended source change in only 120/256 cases.

In the eight-condition test we transfer the direction of the donor's value and MLP messages into the last pass at all positions of layers 6--17, retaining recipient norms and recomputing the gates. For the two source switches, we copy the specified final queries from a donor requesting a different row. The recipient and two donor boards have disjoint sets of eight answers. Of the 210 recipients passing all three single changes, 58 pass all three pairs as well, and 42 also pass the triple. Layout matters. None of the 256 reversed-field cases passes the full conjunction at the original intervention strength.

For the fresh-value test, a signed expression receives the operation through messages from an unrelated word problem. Two separate prefixes each supply their first numerical value at the final L17 query. The 14 possible answers of the original and mixed pairs are distinct. The fully changed target wins 29 times [7.8\%, 15.2\%] and never wins with the original direction, either value omitted, either adjacent position, or substitution at L16. Only three groups satisfy all eight predictions. Six layers follow L17, so even these successes permit downstream candidate construction.

\section{Perturbation strength and conditional loss}
\label{app:dose}
\paragraph{Matching earlier damage.}
We vary the size of two Ouro interventions. The row edit uses the pass-two query above. The operation edit uses the last-position residual after layer 0 of pass two, a site at which the operation edit can be disrupted. We measure the initial loss in a separate run truncated at two passes. We then measure the final loss at four passes. The truncated answer is an observable proxy for initial damage.

On 128 discovery groups we fix the row intervention at full strength and choose the closest operation dose separately for accuracy and complete-answer margin. On validation the accuracy match misses by 8.89 points and the margin match by 0.575 nats, exceeding tolerances of five points and 0.5 nats. Neither comparison controls for damage successfully.

The failed matches reveal a sensitivity. With the two selected doses, the row-minus-operation difference in $K$ for a late block of numerical attention scores remains positive at 31.84 and 36.52 points. For a replay of clean MLP updates it changes sign, from $-16.31$ to $+31.84$ points. The evidence does not support a stable division of labor between rereading numbers and recovering operations.

For a vector $x$ and its reference $x_R$ we use $x+\lambda(x_R-x)$. The row intervention changes the 128-dimensional rotated query after projection. The operation intervention changes a 2,048-dimensional residual. The respective numbers of remaining full layers are 33 and 47 for the two-pass model and 129 and 143 for the four-pass model. Recovery is the two-pass accuracy loss minus the four-pass loss, each relative to the clean model at the same depth. Truncation can change computation and cannot reveal a literal intermediate answer.

\begin{table}[htbp]
\centering
\caption{Dose response on the shared groups. Initial losses use two passes. Margin denotes log probability of the edited answer minus that of the reference answer. Recovery and conditional losses are in percentage points. Norms are measured in different spaces. Entropy changes are in nats at pass-two L14 H1.}
\label{tab:dose}
\begin{tabular}{@{}llrrrrrrr@{}}
\toprule
Edit & $\lambda$ & Initial loss (pp)& Margin loss & Recovery & $K_{\rm digit}$ & $K_{\rm MLP}$ & $K_{\rm word}$ & $\|\Delta\|_2$ / $\Delta H$\\
\midrule
Row &.25&0.00&0.012&0.10&0.68&0.10&0.00&3.68 / 0.355\\
&.50&14.94&0.939&14.84&19.14&32.32&0.00&7.36 / 0.767\\
&.75&62.79&3.578&60.84&37.99&71.78&$-0.20$&11.04 / 0.330\\
&.90&66.70&3.884&64.26&38.67&71.68&0.00&13.25 / 0.068\\
&1&67.09&3.931&64.45&38.57&71.68&$-0.10$&14.72 / $-0.029$\\
\midrule
Sign &.25&$-0.10$&0.746&$-0.20$&0.49&2.93&6.45&2.16 / $-0.054$\\
&.50&15.72&3.357&14.65&2.05&39.84&14.45&4.32 / $-0.088$\\
&.75&47.46&7.400&41.89&4.49&72.66&21.58&6.47 / $-0.068$\\
&.90&60.74&9.785&51.86&6.05&87.01&27.73&7.77 / $-0.036$\\
&1&75.98&11.080&65.14&6.74&87.99&33.11&8.63 / $-0.013$\\
\bottomrule
\end{tabular}
\end{table}

The late digit block recomputes scores for the eight digit keys with the reference query in passes three and four. The MLP block replays the clean update of the corresponding edited prompt at every final-position MLP in both passes. The word block restores the reference state at the operation word after L0 in pass three. Table~\ref{tab:dose} uses the same 1,024 groups as Table~\ref{tab:main}. This is a sensitivity analysis on those groups.

The two selected operation doses are 1 and 0.5. Against the full row dose, their row-minus-operation differences in digit $K$ are 31.84 [28.13, 35.64] and 36.52 [33.30, 39.84] points. The MLP differences are $-16.31$ [$-19.73,-12.89$] and 31.84 [27.83, 35.84]. The word differences are $-33.20$ and $-14.55$ points, but their margin counterparts are $+0.278$ and $-0.089$ nats. The intervention sites and the directions of the perturbations remain confounded with the task.

\section{Multiplication and signed controls}
The generator shuffles two-digit first numbers with seed 27122026. Engineering, pilot, discovery and validation use 1, 5, 16 and 64 distinct first numbers, each crossed with eight alternative tens digits. A random units digit differs from the recipient's. The numerical donor has zero fillers. Its prefix up to the substituted first digit cannot depend on the multiplier. We hold the number pair and row layout fixed over multipliers. The first pilot with addition and subtraction demonstrations yields 138/160 correct products. Using multiplication demonstrations gives 160/160 on the same pilot, 512/512 on discovery and 2,047/2,048 on validation. Only the latter template enters the main multiplication analysis.

\begin{table}[htbp]
\centering\small
\caption{Hits on the arithmetic prediction per 512 groups. The first intervention column omits early perturbation. The other columns include it. Wide means all heads of layers 10--20.}
\begin{tabular}{@{}lrrrr@{}}
\toprule
Task & H1 clean & H1 & Wide late & Wide all\\
\midrule
$\times2$ &1&14&39&72\\
$\times3$ &2&6&20&32\\
$\times4$ &0&9&44&65\\
$\times5$ &7&18&76&123\\
$+2$ &17&58&90&112\\
$99-a$ &0&0&65&298\\
\bottomrule
\end{tabular}
\end{table}

For $99-a$, the changed digit is now in the second operand. The zero-filled donor asks for a negative answer, on which Ouro is wrong on all 512 trials. This condition is diagnostic only. For $a+2$, the fixed shift agrees with arithmetic for every trial. No original recipient expression overlaps the shared experiment.

On multiplication the units, adjacent-position and wrong-head controls all yield zero hits. Introducing the value only in the first two passes yields two. An unrelated random donor yields six. Changing the donor operation suffix preserves all greedy answers and candidate scores. This is a check of prefix isolation. Of the 47 single-head multiplier hits, all remain in the 2,046 trials where the recipient, other row, natural edits and donor are correct. Two outputs in the full set lack a boundary. We count them as failures and exclude their groups only for the descriptive slope. Of 512 groups, 45 have one hit and one has two. Four groups hit on every multiplier in the widest condition.

\end{document}